\documentclass[10pt]{article}
\usepackage[preprint]{tmlr}
\usepackage{amsmath,amssymb,microtype,graphicx,booktabs,array,xcolor,caption}
\usepackage[bookmarks=false,colorlinks=true,allcolors=black,citecolor=blue!35!black,linkcolor=blue!35!black,urlcolor=blue!45!black]{hyperref}
\hypersetup{pdftitle={Beyond the Edited Patches: Cross-Token Recovery after Gradient-Selected Edits in Two Vision Transformers}}
\input{glyphtounicode}\pdfgentounicode=1
\newcommand{\plotwidth}{1}\newcommand{\fig}[3]{\par\begin{minipage}{\linewidth}\centering
\includegraphics[width=\plotwidth\linewidth]{figures/#1.pdf}\captionof{figure}{\textbf{#2} #3}\label{fig:#1}\end{minipage}\par}
\newenvironment{tabblock}[2]{\par\begin{minipage}{\linewidth}\captionof{table}{#2}\label{tab:#1}\centering\small\renewcommand\arraystretch{1.06}\setlength\tabcolsep{4pt}}{\end{minipage}\par}
\newcommand{\cls}{CLS}
\newcommand{\norm}[1]{\lVert #1\rVert_2}

\newcommand{\model}[1]{\texttt{#1}}
\newcommand{\Rsrc}{R_{\mathrm{source}}}
\newcommand{\Roth}{R_{\mathrm{other}}}
\newcommand{\Rall}{R_{\mathrm{all}}}
\newcommand{\ci}[3]{\ensuremath{#1\;[#2,\,#3]}}
\title{Beyond the Edited Patches: Cross-Token Recovery after Gradient-Selected Edits in Two Vision Transformers}
\author{\name Zirui Hu}
\begin{document}
\fancyhead[L]{\small\sffamily Preprint}
\fancyhead[R]{\small\sffamily Not peer reviewed}
\maketitle
\begin{abstract}

How much of the classification margin lost to local edits can the class token recover from unedited patches? I deleted mid-layer neuron contributions at 16 patches in a supervised ViT-B/16 and a zero-shot CLIP ViT-B/16. Selection used clean gradients that credit indirect paths through other patches. In an exploratory analysis of 200 ImageNet images, these edits reduced the mean classification margin by 0.47 and 0.88 logits, respectively. Holding class-token attention at its post-deletion weights in the last five blocks, I restored clean values from the 180 unedited patches alone. This recovered 49.9\% of the loss in ViT and 28.4\% in CLIP. Nearly all of this recovery persisted when patches received clean class-token feedback. Patches with large attention-weighted value changes tended to lie near the edited sites. Equating update lengths reduced the advantage of edited sites over attention-matched controls. For updates from edited positions, the final multilayer perceptron made a positive first-order correction to the classifier's readout on 194 of 200 images in ViT and 107 in CLIP. Thus, both models recovered margin away from the edits, but the last step raised the predicted margin more consistently in the supervised model.
\end{abstract}

\section{Introduction}
Suppose a neuron at the tip of a bird's beak helps distinguish two species. Removing its contribution lowers the score of one species relative to the other. That identifies a site where the computation matters. By the time the class token (\cls) reads the image, however, patches on the bird's feathers may also have changed. Could restoring what \cls\ reads from those other patches recover the lost margin while leaving the beak untouched?

I separate the site of an edit from the sites of readout by restoring values from different groups of patches in the same damaged classifier (Figure~\ref{fig:overview}). The edits favor contributions with a large predicted effect, including effects carried by other patches. Even for these edits, the share recoverable elsewhere is an open question. I find that unedited patches alone restore about three fifths of all-patch recovery in supervised ViT and two fifths in CLIP. This pattern persists when I prevent patches from reading changes to \cls.

A second observation motivates the readout analysis. Averaged per patch, the edited sites recover much more. I compare equal numbers of edited and unedited sites to ask how much of that advantage comes from update length and how much depends on what the network does with the update.

\fig{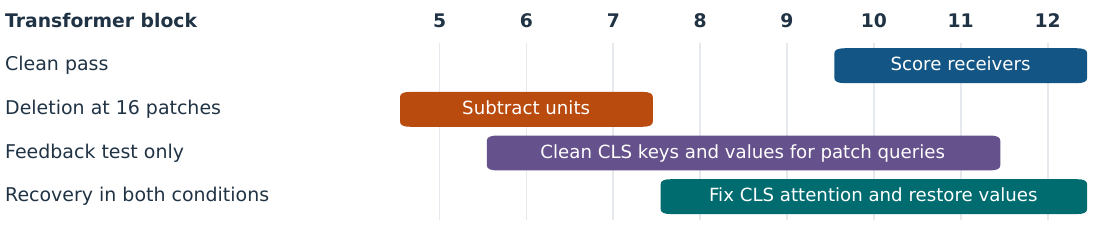}{From a local edit to a change in the classification margin.}{The first possible edit follows block 5 attention. The feedback test changes what patches read from \cls\ in blocks 6--11. Restoration changes what \cls\ reads from patches in blocks 8--12. Post-hoc analysis.}

\clearpage

\subsection{Relation to prior work}

\textbf{Where does the effect of a cue appear?}
A patch can encode class information before the model uses it \citep{vilas,huang}. \citet{izadi} intervene early enough to retain spatial specificity. \citet{wang} follow a cue's influence across tokens and ask how much survives replacement of states in its original region. I start with a neuron deletion and ask how much margin can be recovered by restoring only the values read from outside that region.

\citet{harish} trace printed words into other tokens by measuring attention-weighted inputs from word regions and blocking their transmission. Here the destination is fixed. I rank unedited patches by how much the edit changes their inputs to \cls, then restore selected subsets. 

\citet{bhutani} find that 12--23 ranked encoder tokens recover half the full-token effect after image degradation in vision-language models. Here I restrict ranking to patches outside a known edit set. The denominator is recovery from those unedited patches alone, measured in classification margin.

\citet{window} study a terminal window for class-token readout. I restore values from the same image over five blocks and test whether the effect requires feedback from \cls\ \citep{ma}. This intervention differs from spontaneous compensation after damage \citep{hydra,repair}.

\paragraph{What determines the effect on a decision?}
Rollout, vector norms and token transformations track how signals move \citep{abnar,kobayashi,wu}. Studies of CLIP link heads and neurons to semantic directions \citep{gandelsman24,gandelsman25,dreyer}. Logit and tuned lenses decode intermediate states \citep{lens,tuned}. I combine path interventions \citep{meng,path,zhang} with attribution patching \citep{syed,kramar} to measure how the remaining computation changes the effect of a particular update.

\section{Separating the edit from the readout}
For each image I first remove contributions at 16 patches, the \emph{sources}. I then restore selected values as they enter \cls. This leaves the initial deletion in place and lets me vary which patches supply the restoration.

\paragraph{Models and images.}
Both ViT-B/16 models \citep{vit,clip} read 196 patches and score 1,000 ImageNet classes. Development and evaluation each used two validation images from each of the same 100 classes, with disjoint paths and file hashes. Evaluation accuracy was 81.0\% in supervised ViT and 59.5\% in zero-shot CLIP with a single prompt template.

I repeated the spatial comparison on 200 ClickMe images from 100 classes, nine shared with the evaluation set. ClickMe drew on ILSVRC12 training images \citep{linsley}, so it very likely includes images used to fine-tune ViT. Individual overlap is unknown (Appendix~\ref{app:click}).

I measure the margin $f=z_y-z_{\star}$ between the true class $y$ and the highest-scoring alternative $\star$ on the clean image. I keep this rival fixed within each model and retain incorrect predictions.

\paragraph{Which contributions are removed?}

For each candidate readout block (10--12), I use clean gradients to score how much each multilayer perceptron (MLP) unit at each patch in blocks 5--7 contributes through the patch inputs to \cls. A unit qualifies if another active unit at that site and block matches its output magnitude and empirical nonzero frequency within a factor of two. This permits a same-site substitution check (Appendix~\ref{app:alt}).

I keep one eligible winner per patch and choose the readout block with the largest sum of its 16 highest scores. Block 12 won on 196/200 ViT and 197/200 CLIP images. I subtract each selected unit's output before residual addition, using its activation at that point in the edited run (Appendix~\ref{app:nomination}).

The score credits every route by which a unit changes the patch inputs at the chosen block. A contribution that reaches many other patches can therefore win even if it leaves a weak trace at its own site. This search can enrich recovery away from the sources and favor the last block. I keep all selections fixed when testing recovery.

\clearpage

\paragraph{What changes during restoration?}
A \emph{receiver} is a block where I change what \cls\ reads. In blocks 8--12 I record each head's damaged \cls\ attention row and reuse it in every restoration. This \emph{lock} keeps attention weights fixed while patch queries and the value of \cls\ evolve freely. Restoring a set of patches $A_t$ at block $t$ adds a \emph{context increment} before the output projection,
\begin{equation}
 d_t(A_t)=\mathop{\mathrm{concat}}_{j=1}^{12}
 \sum_{p\in A_t} P^{\rm damaged}_{t,j,(0,p)}
 \big(V^{\rm clean}_{t,j,p}-V^{\rm live}_{t,j,p}\big)\in\mathbb R^{768}.
 \label{eq:write}
\end{equation}
Here $0$ denotes \cls, $j$ a head and $p$ a patch. The increment replaces the current value with its clean counterpart only in the sum read by \cls. An earlier restoration can therefore affect a later $V^{\rm live}$. I write $d_t^\circ$ for the increment evaluated before any restoration, when $V^{\rm live}=V^{\rm damaged}$.

Deletion loss $D$ is the clean margin minus the freely damaged margin. Recovery $R$ is the restored margin minus the locked margin with no restoration. Replaying the damaged attention rows alone reproduces the damaged margin within tolerance.\footnote{The largest within-run discrepancies were $2.86\times10^{-6}$ logits in ViT and $1.34\times10^{-5}$ in CLIP. The separate cross-run replay in Appendix~\ref{app:routes} used the same $2\times10^{-5}$ tolerance.} I report the ratio of mean recovery to mean loss unless stated otherwise.

\renewcommand{\plotwidth}{.94}\fig{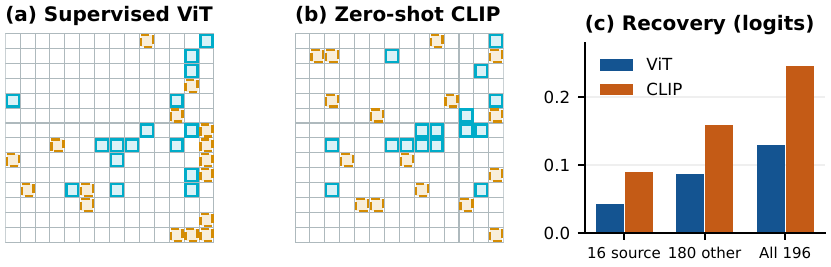}{Patch coordinates for the first ClickMe example, a bell pepper.}{Cyan marks source patches. The photograph is omitted. Dashed orange outlines mark attention-matched controls at block 12. The competitors were grocery store (a) and cucumber (b). In (c), unedited patches recover more than sources in CLIP, as on 79/200 ClickMe images. Post-hoc example.}

The control patches in Figure~\ref{fig:example} are selected separately at each block. Neither selection uses human maps.

\paragraph{Inference.}
I resampled the 100 classes 20,000 times with conditions paired, reporting pointwise 95\% percentile intervals unless indicated. Selection and matching preceded the follow-ups. All main analyses are exploratory. The internally planned insertion tests failed their agreement screen (Appendix~\ref{app:stress}). There was no public preregistration.

\section{How much of the loss can unedited patches recover?}

To answer this question I leave all 16 source values unrestored and restore the other 180 alone. Subtracting source recovery from all-patch recovery would instead measure what the other patches add \emph{after} source restoration. I ran three separate restorations for each deletion, using only the 16 sources, only the 180 unedited patches, or all 196 patches. All three exclude the value of \cls.

Deletion cost \ci{0.466}{0.411}{0.525} logits in ViT and \ci{0.884}{0.811}{0.957} in CLIP on average. The true class fell below its rival on 8 of 162 initially correct ViT predictions and 20 of 119 in CLIP. Median clean margins were 4.12 and 1.01 logits (Appendix~\ref{app:methods}). Mean ClickMe losses were 0.466 and 0.899 logits.

\clearpage

\subsection{Recovery across patches and across images}

\renewcommand{\plotwidth}{.95}\fig{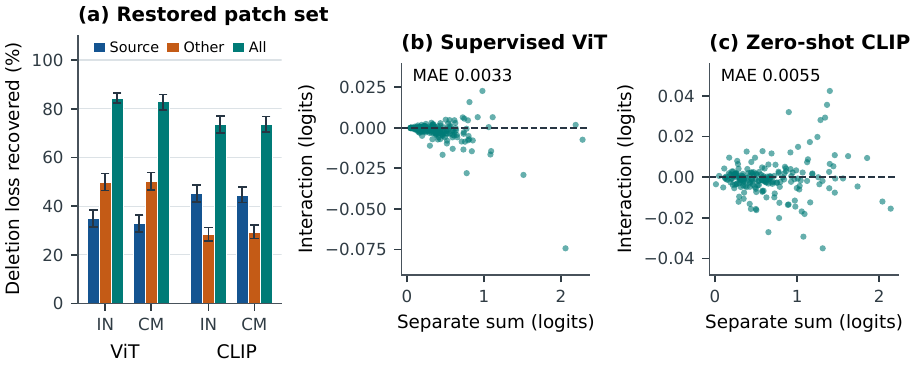}{Spatial support of value restoration.}{(a) Mean recovery divided by mean deletion loss, with 95\% class-bootstrap intervals. IN and CM denote ImageNet evaluation and ClickMe. Colors indicate the 16 source, 180 other and all 196 positions. (b,c) Each point is one evaluation image. The vertical axis gives joint recovery minus the sum of separate recoveries. MAE averages the absolute departure from zero. Post-hoc analysis, 200 images per model and cohort.}
With all 196 patches available, the value path recovered 84.4\% of the mean loss in ViT and 73.5\% in CLIP. Leaving the sources unrestored still recovered 49.9\% and 28.4\% of the loss (Figure~\ref{fig:spatial}a). In other words, \emph{the unedited patches alone recovered 59.1\% and 38.6\% of what all patches together could recover}. On ClickMe the estimates were similar at 50.3\% and 29.4\% of loss, or 60.7\% and 39.8\% of all-patch recovery.

How often did the effect recur? Recovery outside the sources was positive on all 200 images in each ViT sample and on 197 ImageNet and 196 ClickMe images in CLIP. It exceeded source recovery on 151 and 153 images in ViT, compared with 65 and 79 in CLIP.\footnote{Median unedited recovery in logits [quartiles] on ImageNet was \ci{0.169}{0.103}{0.284} in ViT and \ci{0.207}{0.123}{0.326} in CLIP. The median image-level ratio $\Roth/\Rall$ was \ci{0.632}{0.515}{0.748} and \ci{0.433}{0.278}{0.534}. On ClickMe the ratios were \ci{0.687}{0.516}{0.798} and \ci{0.431}{0.286}{0.589}.}

The effect also appeared on misclassified images. For initially correct and incorrect predictions, respectively, unedited patches recovered 52.1\% and 41.5\% of loss in ViT, and 29.3\% and 27.1\% in CLIP.
The comparison changes when set size enters the calculation. Dividing each set's recovery by its patch count gave source-to-complement ratios of 7.87 and 17.91 on ImageNet and 7.34 and 17.07 on ClickMe (Appendix~\ref{app:extra}). This average favors the directly targeted sites, as selection would suggest. It leaves open how many of the other 180 patches matter.

\subsection{Does restoring one set change the contribution of the other?}
At a fixed state the two sums in Eq.~\eqref{eq:write} add exactly. Earlier restorations can change later values, and the final margin is nonlinear. I therefore measured the interaction at the output,
\begin{equation}
 I=\Rall-\Rsrc-\Roth .
\end{equation}
The largest absolute mean interaction was 0.52\% of mean all-patch recovery, although three of four intervals excluded zero. To check for cancellation across images, I also took absolute values before averaging. Mean absolute interactions ranged from 0.00295 to 0.00623 logits (Figure~\ref{fig:spatial}b,c and Table~\ref{tab:spatial}).\footnote{Mean interactions on ImageNet and ClickMe were $-0.00204$ and $-0.00105$ logits in ViT, and $-0.00064$ and $-0.00185$ in CLIP.}

How did the effect reach unedited patches? A patch can read another patch directly, or it can receive information that has already passed through \cls. Both routes could produce the recovery observed here.

\clearpage
\section{How does the effect reach unedited patches?}\label{sec:routes}
I tested the role of feedback on the 200 ImageNet images, then asked where in the grid the largest changes occurred.

\subsection{Recovery persists when patches receive clean class-token feedback}
The first possible edit follows block 5 attention, so \cls\ enters block 6 clean. Patch outputs from block 12 arrive too late to affect classification. In blocks 6--11 I gave patch queries the clean keys and values of \cls\ and recomputed their 197-token softmax. This prevents patches from reading changes to \cls\ while preserving clean class context. The \cls\ residual remained live, with its original damaged attention rows locked in blocks 8--12.

Relative to each condition's own baseline, ViT recovered 0.232 logits in both runs to three decimals. The change of $1.05\times10^{-5}$ logits was below the replay tolerance and is numerically unresolved. CLIP recovery fell from 0.251 to 0.248 logits. The mean reduction was 1.07\% of ordinary recovery, and the mean absolute change was 2.69\% (Appendix~\ref{app:routes}).

Thus, with clean class context available, communication among patches sufficed to preserve nearly all the mean recovery. The result says little about which unedited patches carried it.

\subsection{Which unedited patches carry the largest changes?}
I ranked the 180 patches on the unrestored pass by the energy of their contributions to Eq.~\eqref{eq:write},
\[
 E_p=\sum_{t=8}^{12}\sum_{j=1}^{12}
 \big(P^{\rm damaged}_{t,j,(0,p)}\big)^2
 \norm{V^{\rm clean}_{t,j,p}-V^{\rm damaged}_{t,j,p}}^2 .
\]
I restored the same $k$ highest-ranked locations across all five blocks. This favors large changes by design, while their signs along the decision direction remain unknown. Three random subsets per image provide a size reference, which would average $k/180$ under exact additivity.

\renewcommand{\plotwidth}{.89}\fig{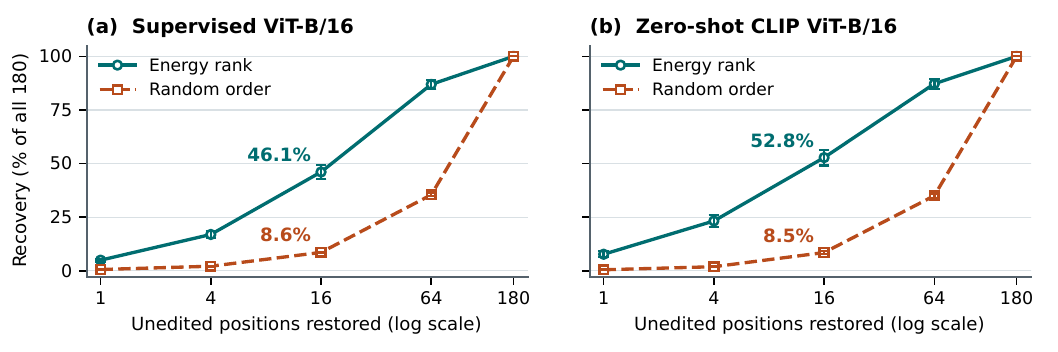}{Recovery from subsets of the 180 unedited positions.}{Each point divides mean recovery for that set by mean recovery for all 180. Bars show pointwise 95\% class-bootstrap intervals, some smaller than the markers. Both curves end at the full set. Post-hoc analysis, 200 ImageNet images per model.}

The top 16 contained 65.8\% and 66.8\% of unedited energy in ViT and CLIP. Restoring them yielded 46.1\% and 52.8\% of the recovery from all 180 (Figure~\ref{fig:routes}). They exceeded the random average (8.6\% and 8.5\%) on 199 and 188 images. The top 64 reached about 87\% in both models.

Where were these 16 patches? In ViT and CLIP, 55.1\% and 53.9\% shared an edge with a source, compared with 35.7\% and 31.1\% after matching distance to the image center. They were 0.53 and 0.58 patch widths closer to a source than expected. Only 25.3\% and 37.6\% overlapped the top 16 by attention alone (Appendix~\ref{app:geometry}). These distances locate the endpoints. They leave open how much recovery came from immediate neighbors.

\clearpage

\section{How much of the source advantage survives length matching?}\label{sec:length}

Sources recovered more per patch on average. They may simply have had larger changes to reverse. To compare sets of equal size at similar attention weights, I now replace the energy ranking with a different control.

\subsection{Matching attention first, then update length}
At each block, in descending score order, I pair each source with the unused unedited patch closest in damaged head-mean \cls\ attention. Across five blocks the 16 controls per block covered a median of 58.5 distinct sites in ViT and 54.5 in CLIP (Figure~\ref{fig:example}).

At natural strength, the sources restored 0.16261 logits in ViT and 0.39931 in CLIP on ImageNet. The attention-matched controls restored 0.05375 and 0.07979 logits.

I recorded the control update length $L_t=\norm{d_t^{\rm ctrl}}$ at each block on the joint control run. On a separate run I scaled each live source update to that length,
$\widetilde d_t^{\rm src}=d_t^{\rm src}\,\norm{d_t^{\rm ctrl}}/\norm{d_t^{\rm src}}$.
Lengths then agree before output projection. The projection can stretch directions differently.\footnote{The ratio of summed source to control lengths after projection was \ci{1.001}{0.996}{1.006} in ViT and \ci{0.985}{0.979}{0.991} in CLIP.}

\begin{tabblock}{sites}{\textbf{Source versus attention-matched controls.} Each cell shows a within-model estimate [95\% interval] for 200 paired images. The differences are in logits. The last column divides mean source recovery at the control length by mean control recovery. Post-hoc analysis.}
\begin{tabular*}{\linewidth}{@{\extracolsep{\fill}}llccc@{}}
\toprule
Model & Cohort & Natural & Norm matched & Matched ratio\\
\midrule
ViT & ImageNet & \ci{0.10886}{0.08931}{0.13100} & \ci{0.00215}{-0.00026}{0.00440} & \ci{1.040}{0.995}{1.083}\\
&ClickMe & \ci{0.10076}{0.07978}{0.12353} & \ci{0.00084}{-0.00135}{0.00303} & \ci{1.016}{0.975}{1.059}\\
CLIP & ImageNet & \ci{0.31952}{0.27483}{0.36831} & \ci{0.02865}{0.02164}{0.03616} & \ci{1.359}{1.261}{1.478}\\
&ClickMe & \ci{0.31626}{0.27454}{0.36092} & \ci{0.02112}{0.01440}{0.02794} & \ci{1.249}{1.162}{1.348}\\
\bottomrule
\end{tabular*}
\end{tabblock}
The ratio of mean source to control recovery fell from 3.03 to 1.04 in ViT and from 5.00 to 1.36 in CLIP (Table~\ref{tab:sites}). Only the ViT difference interval included zero. The matched difference was positive on 112/200 ViT and 155/200 CLIP images.\footnote{Medians [quartiles] were \ci{0.00083}{-0.00346}{0.00916} and \ci{0.01712}{0.00152}{0.04704} logits.}

The choice of length matters. At the observed control lengths, larger updates receive more weight. Giving each image and block unit length in a first-order calculation yielded ratios of \ci{1.182}{1.125}{1.239} and \ci{1.432}{1.323}{1.560} (Appendix~\ref{app:extra}). Both intervals lie above one. The ViT result therefore supports a smaller gap at the observed control lengths, with no claim of equivalence.

\subsection{Could high-norm patches account for the remaining difference?}\label{sec:highnorm}
Attention matching leaves token norms free \citep{registers,jiang}. I counted sources and controls among the ten largest block-12 input norms and correlated the count difference with the matched recovery difference.

ViT controls were enriched among these tokens (14.05\% of the ten versus 1.85\% for sources). The source-minus-control count tracked the recovery gap ($\rho = {}$\ci{-0.339}{-0.463}{-0.208}). Control count also tracked source length ($\rho=0.683$), complicating interpretation.\footnote{ViT source and control means rose from 104.87 and 172.57 at block 11 to 169.86 and 319.54 at block 12 (difference \ci{-149.67}{-182.45}{-118.65}, Table~\ref{tab:norms}). The gap was $+0.00475$ with at least one such control and $-0.00044$ without (100 each), a difference of \ci{0.00519}{0.00108}{0.00928}.}

In CLIP the count gave little support to this account ($\rho = {}$\ci{-0.020}{-0.168}{0.133}). The gap persisted on both correct and incorrect predictions.\footnote{CLIP norms averaged 18.10 and 20.64 (difference \ci{-2.53}{-3.73}{-1.37}). Matched gaps were \ci{0.0293}{0.0199}{0.0396} on correct ($n=119$) and \ci{0.0277}{0.0160}{0.0395} on incorrect predictions ($n=81$).} Selection already favors directions aligned with the decision. How much can the classifier's own direction tell us about the remaining gap?

\clearpage

\section{What does the final classifier miss about individual decisions?}

The classifier supplies a direction that favors the true class over its rival. Does projecting an update onto that direction predict its effect on a particular image? I use the 16 sources and the attention-matched controls from Section~\ref{sec:length}. The decomposition below covers those two sets only.

\subsection{From an update to a margin prediction}

Consider the residual update $\delta_t=W_{O,t}d_t^\circ$ at block $t$. A length predictor uses only its size. A head predictor treats the update as if it reached the classifier unchanged. A full derivative follows the computation from its point of entry. For five-block recovery I compare
\begin{equation}
\widehat R_{\rm norm}=\sum_t a_t\norm{\delta_t},\qquad
\widehat R_{\rm head}=\gamma\sum_t u^\top \delta_t,\qquad
\widehat R_{\rm full}=b\sum_t g_t^\top d_t^\circ .
 \label{eq:pred}
\end{equation}
Here $u$ is the derivative of the margin at the final residual, including final layer normalization and, in CLIP, visual projection and unit normalization. I call this the head derivative (DLA-LN). Raw direct logit attribution (DLA) uses the classifier contrast with the visual projection where applicable, omitting normalization. I estimate $a_t$ and $\gamma$ on development data.

For the full prediction I use attribution patching with $b=1$. I compute the margin gradient $g_t$ at the pre-projection \cls\ context on the damaged pass with all five attention rows locked. The derivative describes infinitesimal changes exactly. Whether it predicts simultaneous finite restorations depends in part on how much earlier updates change the values available at later blocks.

\subsection{A close mean can hide large errors on individual images}

Consider the matched CLIP gap from Table~\ref{tab:sites}. Using the control lengths $L_t$, the unit-slope head predicts a mean of 0.02997 logits, close to the measured 0.02865. Yet its mean absolute error (MAE) across images is 0.01543 logits. The full derivative predicts 0.02856 with MAE 0.00036. Block 12 contributes 0.02687 of that prediction (Appendix~\ref{app:cal}). It was also selected on 197 images, making selection for alignment a plausible contributor to this concentration.

Can a fitted scale absorb the error? For natural source recovery, the fitted head had MAE of 0.02352 logits in ViT and 0.06147 in CLIP, or 14.46\% and 15.37\% of mean absolute recovery. The full derivative gave 0.00183 and 0.00790 logits (1.12\% and 1.98\%) without a fit (Figure~\ref{fig:readout}a).\footnote{With $\gamma=1$, head MAE was 0.04396 and 0.06156 logits. Its paired excess over the full derivative was \ci{0.04214}{0.03517}{0.05034} and \ci{0.05365}{0.04520}{0.06274}. For natural control updates, full-derivative MAEs were 0.00021 and 0.00049.}

\renewcommand{\plotwidth}{.89}\fig{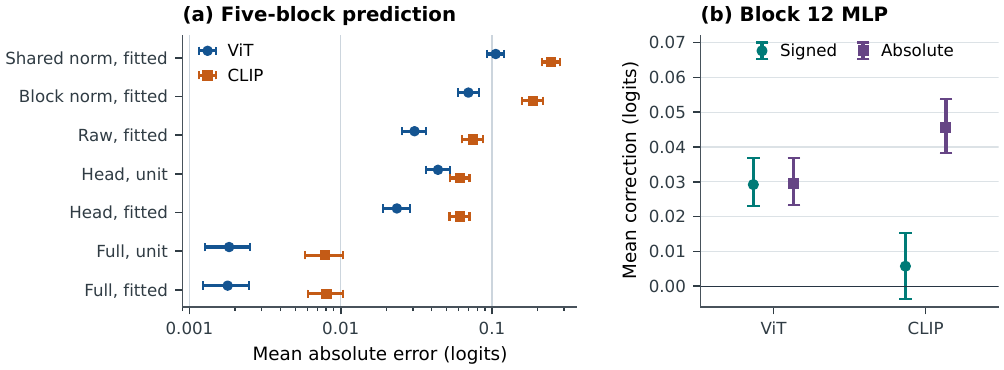}{Predicting recovery and locating the final correction.}{(a) Prediction errors for source recovery in blocks 8--12. Lower error is better. Fitted slopes use separate development data. Unit denotes no fit. Both norm predictors are fitted. (b) Signed and absolute contributions of the last MLP to the first-order prediction. Intervals are pointwise 95\% class-bootstrap intervals, 200 ImageNet evaluation images per model. Post-hoc analysis.}

Restoring sources at block 12 alone recovered 0.13266 logits in ViT and 0.36904 in CLIP, or \ci{81.6}{78.7}{84.0}\% and \ci{92.4}{89.9}{94.6}\% of joint source recovery. At that point only one MLP separates the update from the head. What does that last computation change?

\clearpage

\subsection{The final MLP correction differs in sign across images more often in CLIP}
To isolate the contribution of that MLP to the prediction, let $\lambda_t^{\rm in}$ and $\lambda_t^{\rm out}$ denote margin gradients at the \cls\ residual before and after the MLP. By the chain rule $g_t=W_{O,t}^{\top}\lambda_t^{\rm in}$, so $g_t^\top d_t^\circ=(\lambda_t^{\rm in})^\top\delta_t$. Adding and subtracting the post-MLP and head derivatives yields
\[
 g_t^\top d_t^\circ = u^\top \delta_t + (\lambda_t^{\rm in}-\lambda_t^{\rm out})^\top \delta_t
                  + (\lambda_t^{\rm out}-u)^\top \delta_t .
\]
The three terms describe the direct head projection, the correction from the current MLP and the correction from later blocks. At block 12 the last term vanishes. This identity leaves the sign and size of the MLP correction open. It describes local sensitivity, without ablating the MLP.

In ViT, the final MLP increased the predicted margin change from source updates on 194/200 images. Its signed mean of \ci{0.02921}{0.02297}{0.03673} logits nearly equaled its mean absolute magnitude of 0.02947. In CLIP, a mean absolute correction of 0.04566 logits left a signed mean of only \ci{0.00575}{-0.00366}{0.01522}. Positive corrections on 107/200 images largely canceled negative corrections on the others (Figure~\ref{fig:readout}b).
The same contrast appeared for attention-matched controls, with positive corrections on 193/200 and 106/200 images (Appendix~\ref{app:restricted}). This pattern extends beyond the selected source sites.

The distinction helps explain why rescaling the head worked better in ViT. The fitted slopes were 1.255 and 0.997. On development data the final MLP accounted for $+0.249$ and $-0.002$ of $\gamma-1$ (Appendix~\ref{app:slope}). A single scale captures a consistent gain more readily than changes of opposite signs.

\subsection{How far does the linear approximation hold?}
Two checks separate dependence on the last block from dependence on update size. First, restricting restoration to blocks 8--11 gave relative errors of 53.69\% and 73.26\% for the unit-slope head and 1.25\% and 2.77\% for the full derivative.\footnote{For blocks 8--12, joint source recovery minus the sum of separate recoveries averaged $-0.00026$ and $+0.00030$ logits. Mean absolute departures were 0.00050 and 0.00188.}

Second, I scaled the source update at the chosen receiver alone, predicting $k g_t^\top d_t^\circ$. From $1\times$ to $8\times$, mean absolute relative error rose from 0.64\% to 5.38\% in ViT and from 1.57\% to 10.61\% in CLIP. Both means fell below prediction at $8\times$ (Figure~\ref{fig:dose}). The sweep gives no sharp breakpoint.

\renewcommand{\plotwidth}{.72}\fig{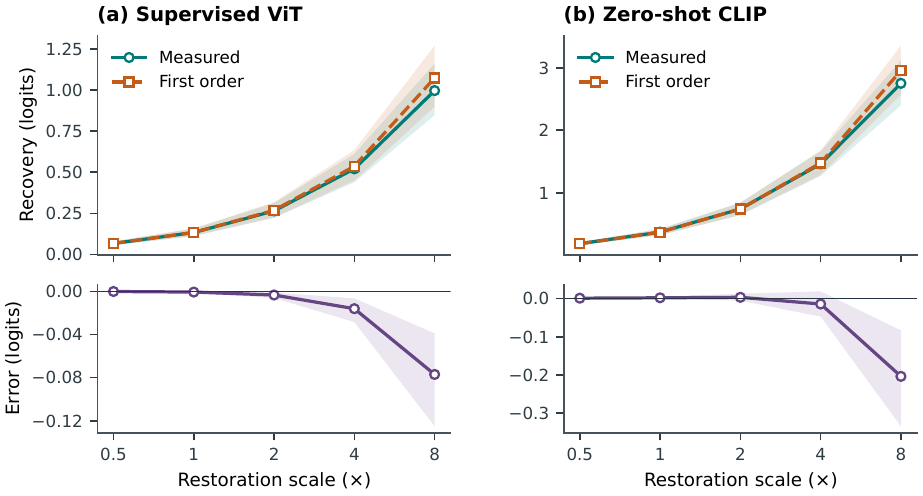}{Departures from the local linear prediction.}{Shading shows pointwise 95\% class-bootstrap intervals for means (top) and paired observed minus predicted differences (bottom). Only the chosen receiver is scaled (block 11 on 4 ViT and 3 CLIP images, block 12 otherwise). Equal spacing denotes doublings. Post-hoc sweep, 200 evaluation images per model.}

\clearpage

\begingroup
\setlength{\parskip}{2.2pt}
\section{Discussion}

A patch identified by a local edit tells us where a computation mattered. It leaves open where a later layer reads its consequences. In these two models, restoring values from outside the edited set recovered about half the loss in ViT and over a quarter in CLIP, even with clean class-token feedback (Table~\ref{tab:summary}). Large changes often occurred near the sources. A map of the edited positions alone would miss these potential readout sites.

\begin{tabblock}{summary}{\textbf{Post-hoc results on 200 images per sample.} Intervals are 95\%, except feedback (Bonferroni 97.5\%, numerically unresolved in ViT). The first six percentages use mean loss, the next two use mean unedited recovery. Five-block errors use source updates. Single-block error is relative to the prediction.}
\renewcommand\arraystretch{1.00}
\begin{tabular*}{\linewidth}{@{\extracolsep{\fill}}llcc@{}}
\toprule
Endpoint & Set & Supervised ViT & Zero-shot CLIP \\
\midrule
Source only (\%) & IN & \ci{34.93}{31.46}{38.50} & \ci{45.19}{41.63}{48.75}\\
Other patches only (\%) & IN & \ci{49.93}{46.37}{53.48} & \ci{28.38}{25.61}{31.30}\\
All patches (\%) & IN & \ci{84.42}{82.41}{86.50} & \ci{73.51}{70.01}{76.92}\\
\midrule
Source only (\%) & CM & \ci{32.81}{29.47}{36.35} & \ci{44.58}{41.47}{47.75}\\
Other patches only (\%) & CM & \ci{50.29}{46.72}{53.89} & \ci{29.37}{26.72}{32.21}\\
All patches (\%) & CM & \ci{82.88}{79.39}{85.83} & \ci{73.75}{70.57}{76.87}\\
\midrule
Feedback reduction (\%) & IN & \ci{0.0045}{0.0007}{0.0082} & \ci{1.07}{0.35}{1.85}\\
Energy top 16 (\%) & IN & \ci{46.09}{42.73}{49.52} & \ci{52.81}{49.11}{56.52}\\
\midrule
Matched site difference (logits) & IN & \ci{0.00215}{-0.00026}{0.00440} & \ci{0.02865}{0.02164}{0.03616}\\
Matched site difference (logits) & CM & \ci{0.00084}{-0.00135}{0.00303} & \ci{0.02112}{0.01440}{0.02794}\\
\midrule

Per-block norm MAE (logits) & IN & \ci{0.06986}{0.05956}{0.08153} & \ci{0.18645}{0.15774}{0.21829}\\
Fitted head MAE (logits) & IN & \ci{0.02352}{0.01901}{0.02887} & \ci{0.06147}{0.05240}{0.07100}\\
Full derivative MAE (logits) & IN & \ci{0.00183}{0.00126}{0.00252} & \ci{0.00790}{0.00580}{0.01033}\\

Single-block relative error at $1\times$ (\%) & IN & \ci{0.64}{0.51}{0.79} & \ci{1.57}{1.12}{2.21}\\
\bottomrule
\end{tabular*}
\end{tabblock}

There is a second limit to what such a map can tell us. The classifier projection can predict the mean while missing individual decisions. For both sets of 16 patches, the final MLP usually raised the predicted margin change in ViT. In CLIP, averaging across images concealed substantial corrections in both directions. The signed mean alone hides that difference.

\subsection{Scope and what I do not claim}\small\label{sec:scope}
\textbf{Models and data.} The comparison concerns two checkpoints. It cannot identify a training-objective effect. ClickMe likely overlaps supervised training. The planned insertion contrasts failed their agreement screen, leaving transfer unresolved (Appendix~\ref{app:stress}).

\textbf{Selection.} The clean score credits indirect paths. Replacing units at fixed sites also changes damage (Appendix~\ref{app:alt}). The original class seed and rejected candidates are unavailable.

\textbf{Path restriction.} The attention lock isolates one value path. Restoring all patches leaves 15.6--26.5\% of the loss unexplained. Earlier \cls\ states and changes in attention could contribute.

\textbf{Residual advantage.} Matching mean attention leaves per-head weights and token norms free. The cause of the CLIP gap remains open. Recovery for attention-ranked subsets is unmeasured.

\textbf{Attribution.} The derivative analysis excludes the full unedited set. It establishes no general ranking of methods or biological mechanism. Statistical replay passed. End-to-end validation of the inference driver remains pending.

\textbf{Future work.} Selecting edits without class gradients would test whether the spatial pattern persists. Extending the MLP decomposition to all unedited patches would connect the two analyses directly.

\section*{Broader Impact Statement}
I used public classifiers and existing aggregated saliency maps, with no new human data collection or high-risk deployment. Interpreting restoration maps as human explanations could mislead users about classifier reliability.
\endgroup
\makeatletter
\if@preprint
\subsubsection*{Acknowledgments}
{\small I thank Thomas Serre and Drew Linsley for their support during my time at Brown University and for their feedback on an earlier version of this work. Part of this research was conducted using computational resources and services at the Center for Computation and Visualization, Brown University.\par}
\fi
\makeatother
\clearpage

\begingroup\fontsize{8.6}{9.9}\selectfont\setlength{\bibsep}{1.15pt}\setlength{\parskip}{0pt}
\bibliography{references}
\endgroup

\clearpage\renewcommand{\arraystretch}{1}
\appendix
\section{Implementation and statistical details}\label{app:methods}
\subsection{Checkpoints, inputs and margin}
The supervised checkpoint was \model{google/vit-base-patch16-224} (revision \model{3f49326e}). I resized RGB inputs to $224\times224$ by bilinear interpolation and used mean and standard deviation 0.5 on each channel. The model retained its 1,000-way classifier. For \model{openai/clip-vit-base-patch16} (\model{57c21647}), I resized the shorter side to 224 by bicubic interpolation, center-cropped, and applied the checkpoint normalization. For each of 1,000 classes I used the prompt \emph{a photo of a [class name].} Logits were the dot products of normalized projected image and text embeddings multiplied by the checkpoint's exponentiated logit scale. ClickMe inputs followed the common geometry in Appendix~\ref{app:click}.

Both models use 12 blocks (one-based), 12 heads of width 64, hidden width 768 and MLP width 3,072. Altered networks retain the original rival. The median clean margin [quartiles] was \ci{4.12}{0.72}{7.19} in ViT and \ci{1.01}{-1.30}{3.26} in CLIP. Evaluation accuracies were 81.0\% and 59.5\%.

I used the 100 development synsets. Their original draw and seed were unavailable. For evaluation I ordered the same synsets and their validation filenames by SHA-256 with prefix \texttt{AB1:13701:}, excluded previously listed files and matching hashes, and took two eligible images per class. The third eligible image in each of the first 16 classes supplied the insertion calibration set. All 416 paths and file hashes are distinct.

\subsection{Nomination and deletion}\label{app:nomination}
Let $c_t$ denote the clean \cls\ context before output projection and let $c_t^{\rm patch}$ exclude the \cls\ value from its weighted sum. For receiver $t\in\{10,11,12\}$ I computed
\begin{equation}
 q_t=\mathrm{stopgrad}(\nabla_{c_t} f)^\top c_t^{\rm patch},
 \qquad
 s_{t,\ell,p,n}=h_{\ell,p,n}\,w_{\ell,n}^{\top}\nabla_{m_{\ell,p}}q_t .
\end{equation}
Here $m_{\ell,p}$ is the output of the MLP at patch $p$ in block $\ell\in\{5,6,7\}$, $h$ is the post-activation of unit $n$, and $w$ is the corresponding output column. Differentiating through the clean patch sum allows both attention and values to vary during selection. The clean margin gradient is held fixed in $q_t$.

For GELU and QuickGELU I counted stored $h\ne0$, including negative values. On 100 reference images (one per class), $N=19{,}600$ patches per block gave frequency $(\sum_i\mathbf{1}\{h_i\ne0\}+0.5)/(N+1)$. Exact zeros depend on floating-point evaluation. Near-unit frequency offers little selectivity.

I required that a comparable alternative unit could be deleted at the same site. For magnitude $\eta=|h|\norm{w}$ and frequency $\nu$, a different unit had to have positive magnitude and ratios of magnitude and frequency in $[1/2,2]$. If necessary I moved down the positive scores at that patch. I kept one winner per patch across layers, selected the 16 highest scores, and maximized their sum over candidate targets. Only the selected candidates were saved. How often the filter excluded the top candidate cannot be recovered from these records.

I subtracted $h_{\ell,p,n}w_{\ell,n}$ at each nominated output, computing the activation on the edited forward pass. Later selected activations can therefore reflect earlier subtractions. The vectors from this pass were frozen for paired tests. Blocks 5, 6 and 7 contributed 33.59\%, 32.34\% and 34.06\% of evaluation selections in ViT, and 24.47\%, 31.25\% and 44.28\% in CLIP.

\subsection{Uncertainty}

I recomputed ratios from sums in every class resample, conditioning on checkpoints and fits. Cross-class pairs resample both ends jointly, excluding same-class links. I used Bonferroni 97.5\% intervals for live feedback (two models, logits and ratios reported separately) and planned insertion contrasts (two per model). Other intervals are pointwise.

\paragraph{Reproduction.} I checked archived ranks, permutations and margins. The offline driver requires local images and weights. Its validation status is reported in Section~\ref{sec:scope}.

\paragraph{Use of AI tools.} I used ChatGPT, Codex, Claude and Gemini for assistance with code, analysis, drafting and revision. I take responsibility for this preprint.

\clearpage
\section{Spatial and directional checks}
\subsection{Two distinct additivity tests}
Spatial interaction compares two disjoint patch sets, each restored across five blocks. Table~\ref{tab:spatial} gives the signed and absolute interaction statistics. With no equivalence threshold specified, approximate additivity describes their size relative to the measured recovery.

\begin{tabblock}{spatial}{\textbf{Recovery from complementary sites and spatial interaction.} Each row uses 200 paired images. The percentage column divides mean non-source recovery by mean all-patch recovery. Other columns are in logits. Brackets give 95\% intervals. Post-hoc analysis.}
\begin{tabular*}{\linewidth}{@{\extracolsep{\fill}}llccc@{}}
\toprule
Model & Cohort & Other / all (\%) & Mean interaction & Mean absolute interaction\\\midrule
ViT & ImageNet & \ci{59.14}{55.12}{63.08} & \ci{-0.00204}{-0.00313}{-0.00111} & \ci{0.00330}{0.00248}{0.00432}\\
& ClickMe & \ci{60.68}{56.85}{64.36} & \ci{-0.00105}{-0.00180}{-0.00025} & \ci{0.00295}{0.00236}{0.00363}\\
CLIP & ImageNet & \ci{38.61}{35.05}{42.25} & \ci{-0.00064}{-0.00202}{0.00077} & \ci{0.00550}{0.00443}{0.00667}\\
& ClickMe & \ci{39.83}{36.52}{43.20} & \ci{-0.00185}{-0.00314}{-0.00055} & \ci{0.00623}{0.00515}{0.00743}\\
\bottomrule
\end{tabular*}
\end{tabblock}

For the separate test across blocks, I restored the 16 source sites one block at a time under the same five-block lock. The joint recovery minus the sum of the five single-block recoveries was \ci{-0.00026}{-0.00046}{-0.00011} in ViT and \ci{0.00030}{-0.00013}{0.00072} in CLIP. Mean absolute departures were 0.00050 and 0.00188. Restoring block 12 alone recovered 0.13266 and 0.36904 logits. Selection often targeted this block.

\subsection{Predictor calibration and norm matching}\label{app:cal}
For each model, the shared norm ($a_t=a$) and calibrated full regressions in Eq.~\eqref{eq:pred} used $200\times5\times2$ development observations. The slopes $(a,b)$ were $(0.06208,0.99930)$ in ViT and $(1.19009,1.00544)$ in CLIP. Appendix~\ref{app:dla} gives the block-specific fits. The gradient is recomputed for each damaged input, including in altered networks.

To predict the matched contrast let $d_{t,\rm src}^\circ$ and $d_{t,\rm ctrl}^\circ$ denote baseline source and control increments, and let $L_t$ denote the norm recorded in the separate five-block control restoration. Then
\begin{equation}
 \widehat{R}_{\rm matched}-\widehat{R}_{\rm control}
 =b\sum_t g_t^\top\left(\frac{L_t}{\norm{d_{t,\rm src}^\circ}}d_{t,\rm src}^\circ-d_{t,\rm ctrl}^\circ\right).
\end{equation}
The prediction uses the source direction at zero restoration. The intervention uses the current source direction and rescales it to $L_t$ at each block. I use $b=1$ for unit-slope predictions. Matching was undefined for a required norm at or below $10^{-10}$. All 200 evaluation images contributed. Greedy spatial matching resolves exact attention ties by smaller patch index.

In CLIP, the block-12 summand averaged \ci{0.02687}{0.02031}{0.03399} logits and the first four together averaged \ci{0.00169}{-0.00006}{0.00342}. In ViT these terms were \ci{0.00075}{-0.00127}{0.00269} and \ci{0.00141}{0.00079}{0.00204}. These are post-hoc terms of one joint prediction. They do not estimate finite effects of restoring blocks individually.

\subsection{Dose response and a shared quadratic correction}\label{app:dose}
At $0.5,1,2,4,8$ times the natural restoration, mean absolute relative errors were 0.31, 0.64, 1.30, 2.63 and 5.38\% in ViT and 0.79, 1.57, 3.05, 5.69 and 10.61\% in CLIP. At $8\times$, mean observed minus predicted recovery was \ci{-0.0771}{-0.1251}{-0.0390} and \ci{-0.2035}{-0.3337}{-0.0837}, respectively.

I averaged $|R(k)-\widehat R(k)|/|\widehat R(k)|$ across images. No prediction was exactly zero. To test whether the dose curve supported a common second-order correction, I fit $R_i(k)\simeq k g_{i,t}^\top d_{i,t}^\circ+\beta k^2$ on four folds of classes and evaluated the held-out fifth, rotating over five folds. Across all doses, RMSE decreased from 0.1522 to 0.1489 in ViT and from 0.3931 to 0.3870 in CLIP. MAE increased from 0.0252 to 0.0321 and from 0.1007 to 0.1085. The benefit of a common correction depends on the error criterion.

\clearpage
\section{Human maps and token norms}\label{app:click}
\subsection{Coordinate matching and heatmap baselines}
To check whether selected sites coincide with human annotations, I sampled two images per class from the ClickMe validation release \citep{linsley,fel}. From 9,614 distinct images I grouped eligible RGB hashes by label, keeping unambiguous labels with at least two eligible images. NumPy PCG64 (seed 20261208) sampled 100 sorted class labels without replacement, then two images per label from hash-sorted lists. The first selected image supplies Figure~\ref{fig:example}. The 200 images had 382 records and 373 distinct heatmap payloads. I averaged distinct maps per image and normalized patch mass by total mass. Participant identities were unavailable. I resized each $256\times256$ RGB field bilinearly to $224\times224$ without further cropping. None matched any of the 50 same-class ImageNet validation candidates exactly, precluding registration of official boxes. This test cannot establish training exposure or disjointness.

Each baseline in Table~\ref{tab:click} selected 16 positions. Class-conditional scores were the within-patch Euclidean norms of the margin gradient with respect to normalized pixels and of its elementwise product with those pixels. Rollout multiplied row-normalized averages of the identity and head-mean attention through all 12 blocks. Final-block attention used the clean head-mean \cls\ row. Neither attention baseline is conditioned on the true label.

\begin{tabblock}{click}{\textbf{Human heatmap mass at source sites minus baseline sites.} Percentage points [95\% intervals] for 200 images. Source mass averaged 27.68\% in ViT and 25.95\% in CLIP. Post-hoc external check.}
\begin{tabular*}{\linewidth}{@{\extracolsep{\fill}}llcc@{}}
\toprule
Conditioning & Comparator & Supervised ViT & Zero-shot CLIP\\\midrule
Class conditional & Gradient $\times$ input & \ci{11.93}{9.49}{14.44} & \ci{14.94}{12.88}{17.05}\\
& Input gradient & \ci{10.41}{8.22}{12.65} & \ci{14.17}{12.05}{16.34}\\
Class agnostic & Attention rollout & \ci{1.01}{-1.20}{3.19} & \ci{14.62}{12.39}{16.90}\\
& Final \cls\ attention & \ci{15.20}{12.73}{17.74} & \ci{10.25}{8.31}{12.23}\\
\bottomrule
\end{tabular*}
\end{tabblock}

\textbf{Foreground.} I thresholded a fixed U$^2$-NetP mask \citep{qin} at 128/255 and required at least 64 foreground pixels per patch. Among 180 images (98 classes) with enough foreground patches, the source advantage over uniform foreground sampling was 5.94 and 4.66 points. Matching radial distance within this pool left \ci{3.28}{1.05}{5.52} and \ci{2.57}{0.12}{5.05} points. Within the inferred foreground, mean heatmap mass per source patch exceeded that per other patch by 0.91 and 0.90 points (190 and 192 eligible images). These are spatial associations conditional on the estimated mask.

\subsection{Norms of the incoming patch tokens}
Averaged over the five blocks, the source minus control difference in input norm was \ci{-43.92}{-53.87}{-34.85} in ViT and \ci{0.10}{-0.58}{0.80} in CLIP. For CLIP the continuous five-block difference correlated weakly with matched recovery ($\rho = {}$\ci{-0.021}{-0.167}{0.129}). Section~\ref{sec:highnorm} separately tests count differences for overlap with the ten highest-norm patches at block 12. I ranked all 196 patch tokens within each image and block. I used the difference in integer counts for correlations and divided each count by ten for Table~\ref{tab:norms}. A uniform set of 16 patches would contain 8.16\% of the top ten on average.

\begin{tabblock}{norms}{\textbf{Patch residual norms and high-norm membership.} Source / control means use the ordinary damaged pass before attention layer normalization. Top ten reports the fraction of the ten highest-norm patches that belong to the indicated set, as a percentage. Post-hoc evaluation analysis, 200 images per model.}
\begin{tabular*}{\linewidth}{@{\extracolsep{\fill}}lrrrr@{}}
\toprule
&\multicolumn{2}{c}{Supervised ViT}&\multicolumn{2}{c}{Zero-shot CLIP}\\
\cmidrule(lr){2-3}\cmidrule(l){4-5}
Block & Token norm & Top ten (\%) & Token norm & Top ten (\%)\\\midrule
8 &67.05 / 65.99&2.25 / 1.35&6.69 / 5.50&19.10 / 18.20\\
9 &77.23 / 77.29&2.50 / 1.30&11.63 / 10.12&19.10 / 15.95\\
10 &86.56 / 89.77&2.25 / 1.30&13.15 / 12.45&18.40 / 18.10\\
11 &104.87 / 172.57&2.05 / 7.30&15.98 / 16.35&17.70 / 22.25\\
12 &169.86 / 319.54&1.85 / 14.05&18.10 / 20.64&17.80 / 27.70\\
\midrule
Mean &101.12 / 145.03&2.18 / 5.06&13.11 / 13.01&18.42 / 20.44\\
\bottomrule
\end{tabular*}
\end{tabblock}

\clearpage
\section{Planned insertion test and functional screen}\label{app:stress}
\subsection{Health of the perturbed networks}
I inserted one frozen copy of block 6, 10, 11 or 12 after block 9, keeping the original blocks 10--12. Copy 6 was a middle-layer control. I reused the original deletion and rival, restored values only at the inserted copy and locked only its damaged \cls\ attention. Later attention evolved freely. The native reference used only block 12. The planned screen required at least 50\% agreement with clean original predictions on the development and evaluation sets. Copy 12 reached 40\% and 43\% in ViT, and 0\% and 0.5\% in CLIP. Table~\ref{tab:ins} reports evaluation diagnostics.

\begin{tabblock}{ins}{\textbf{Insertion diagnostics.} Agreement and accuracy are percentages. Loss and recovery are in logits. Scaled copy 12 scales the whole block update, including the projected attention increment (direct norm). The 50\% screen was planned. Other measures are post hoc ($n=200$ per model).}
\begin{tabular*}{\linewidth}{@{\extracolsep{\fill}}llrrrrr@{}}
\toprule
Model & Receiver & Agreement & Accuracy & Loss & Recovery & Direct norm\\\midrule
ViT & Native 12 &100.0&81.0&0.46554&0.13266&2.49198\\
& Copy 6 &93.5&79.0&0.43013&$-0.00035$&0.12628\\
& Copy 10 &91.0&74.5&0.42009&0.00644&0.32017\\
& Copy 11 &84.0&77.5&0.27785&0.01361&0.62851\\
& Copy 12 &43.0&41.5&0.07063&0.01492&2.03464\\
& Scaled copy 12 &73.5&69.0&0.18017&0.01081&0.97944\\
\midrule
CLIP & Native 12&100.0&59.5&0.88353&0.36904&0.23902\\
& Copy 6 &78.0&55.5&0.66715&0.00094&0.02646\\
& Copy 10 &83.0&57.5&0.63699&0.00505&0.04780\\
& Copy 11 &30.5&26.0&0.25035&0.00472&0.09480\\
& Copy 12 &0.5&1.0&0.02503&0.03274&0.19298\\
& Scaled copy 12 &21.0&19.5&0.21175&0.02106&0.06471\\
\bottomrule
\end{tabular*}
\end{tabblock}

\begin{tabblock}{stress}{\textbf{Recovery differences at a fixed insertion depth.} Each contrast subtracts the indicated neighbor from copy 12 on the same 200 images. The two primary contrasts per model were frozen internally (Bonferroni-adjusted 97.5\% intervals). The last three columns evaluate the gradient predictor post hoc. Error is observed minus predicted contrast. MAE averages absolute errors across images. All quantities except Spearman $\rho$ are in logits.}
\begin{tabular*}{\linewidth}{@{\extracolsep{\fill}}llrrrr@{}}
\toprule
Model & Neighbor & Recovery difference & Mean error & Image MAE & Spearman $\rho$\\
\midrule
ViT & 10 & \ci{0.00848}{0.00518}{0.01225} & $+0.00012$ & 0.000328 & 0.99958\\
 & 11 & \ci{0.00131}{-0.00216}{0.00472} & $+0.00015$ & 0.000352 & 0.99929\\
CLIP & 10 & \ci{0.02769}{0.01634}{0.04219} & $-0.00048$ & 0.001845 & 0.99801\\
 & 11 & \ci{0.02802}{0.01167}{0.04698} & $-0.00038$ & 0.002594 & 0.99869\\
\bottomrule
\end{tabular*}
\end{tabblock}

I recomputed gradients in each copy condition using the development slope. Table~\ref{tab:stress} compares measured and predicted within-image contrasts. CLIP accuracy fell from 59.5\% to 1.0\% with copy 12. The fixed margin can still change even if a third class wins. The failed screen precludes a functional transfer conclusion.

\subsection{Matching the update scale}
For input tokens $H$ and copy $F_{\kappa}$, I calibrated on the 16 separate images using
\begin{equation}
 H'=H+\alpha(F_{12}(H)-H),\quad
 \xi_{\kappa}(H)=\frac{\|F_{\kappa}(H)-H\|_F}{\|H\|_F},\quad
 \alpha=\frac{\mathbb E[\xi_{10}(H)]}{\mathbb E[\xi_{12}(H)]}.
\end{equation}
The multipliers were 0.48138 and 0.33532. The direct attention contribution had equivalent norms of 0.29821 and 0.11689 before projection and 0.97944 and 0.06471 after projection. The full block includes the response of the MLP. Its total restoration-induced output norm was not recorded.

\clearpage

\section{Direct attribution and downstream sensitivity}\label{app:dla}
\subsection{Predictor definitions and calibration}
I fixed all slopes using development images. Each model contributed 200 images, five blocks and two site sets, with outcomes measured in separate single-block interventions. For scalar feature $x$ and observed recovery $R$, the fitted coefficient was $\sum xR/\sum x^2$. The per-block norm model used 400 observations per fit. The five fitted slopes in block order were $(0.00976,0.01012,0.01217,0.03254,0.06486)$ for ViT and $(0.05153,0.06494,0.06834,0.19910,1.40655)$ for CLIP. Each shared fit used 2,000 observations from 200 distinct images. The resampling intervals condition on these fits. As a sensitivity check I instead fit all five norm coefficients and an intercept jointly on the 400 development set restorations (source and control). The resulting joint source MAEs were 0.06297 in ViT and 0.18839 in CLIP.

Let $\zeta$ be the final damaged \cls\ residual before normalization. For ViT the raw direction is the true minus rival classifier row. For CLIP it is $\tau W_{\rm vis}^{\top}(e_y-e_\star)$ with logit scale $\tau$ and unit text vectors $e_y,e_\star$. Raw slopes were 0.16724 and 0.32268. The head derivative $u=\nabla_{\zeta} f$ differentiates the normalization statistics. Its slopes were 1.25487 and 0.99694. Relative to the unit head derivative, calibration changed MAE by \ci{-0.02045}{-0.02481}{-0.01650} and \ci{-0.00008}{-0.00029}{0.00013}.

\renewcommand{\plotwidth}{.92}\fig{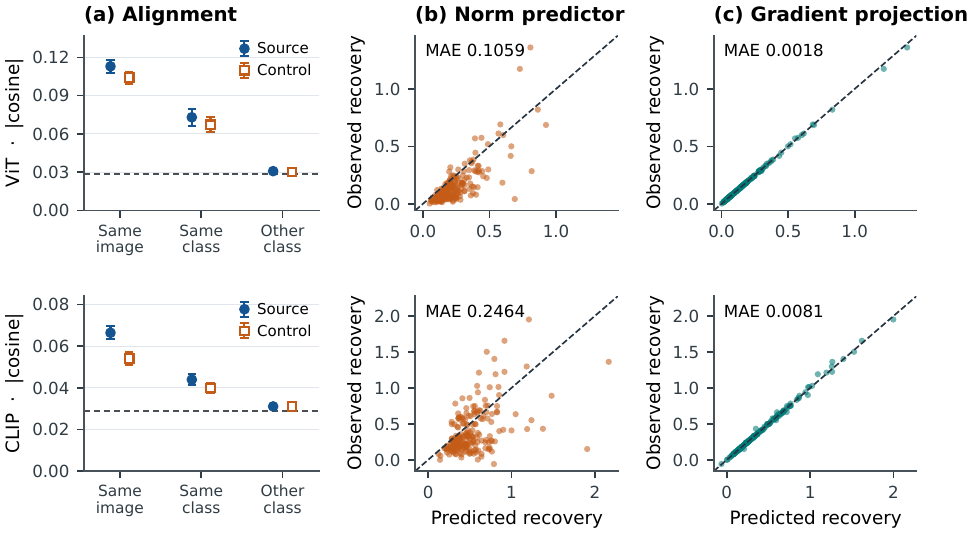}{Alignment and calibrated prediction on ImageNet.}{(a) Absolute cosine of the pre-projection write with a paired gradient from the same block. Bars indicate 95\% class-bootstrap intervals. The dashed line is the mean absolute cosine for independent isotropic directions in 768 dimensions (0.02880). (b,c) Joint source recovery in logits, with a shared slope fit on development images for each predictor. Panel (c) uses the fitted full derivative (CLIP MAE 0.0081), slightly above the unit-slope MAE of 0.0079 in Table~\ref{tab:summary}. Each point is one of 200 evaluation images per model. Dashed diagonals mark identity. Post-hoc analysis.}

\subsection{What the predictors observe}
Both fitted predictors in Figure~\ref{fig:diagnostics} receive image-specific restoration vectors. Only the gradient predictor also uses the damaged network's local response. To evaluate restoration in blocks 8--11, I omit the last increment but keep attention locked in all five. Normalized MAE is $\sum_i|\widehat R_i-R_i|/\sum_i |R_i|$. It differs from averaging relative errors over images (Appendix~\ref{app:dose}).
\clearpage
\section{Weighting, uncertainty and calibration}\label{app:extra}
\subsection{Three ratios with different denominators}
Let $Q$ be mean source recovery divided by mean control recovery, and let $Q_{\rm match}$ use source recovery at the control length. At each block both matched conditions receive the same pre-projection length on each image. The ratio retains the weighting induced by these lengths. Table~\ref{tab:weight} reports the contraction $100(1-\log Q_{\rm match}/\log Q)$ on the log scale and the reduction in the original difference. Either can exceed 100\% if the contrast reverses. These are descriptive changes under one intervention convention, not mediation fractions.

\begin{tabblock}{weight}{\textbf{Set density and length matching.} Density divides recovery per source patch by recovery per unedited patch across the full complement. The remaining columns use 16 matched controls per block. Post-hoc estimates [95\% intervals], 200 images per row. Matched ratios appear in Table~\ref{tab:sites}.}
\footnotesize
\begin{tabular*}{\linewidth}{@{\extracolsep{\fill}}llcccc@{}}
\toprule
Model & Set & Density ratio & Natural $Q$ & Log contraction (\%) & Gap reduction (\%)\\\midrule
ViT & IN &\ci{7.87}{6.66}{9.25}&\ci{3.03}{2.68}{3.40}&\ci{96.5}{93.1}{100.5}&\ci{98.0}{96.2}{100.3}\\
& CM &\ci{7.34}{6.27}{8.58}&\ci{2.94}{2.54}{3.39}&\ci{98.5}{95.2}{102.6}&\ci{99.2}{97.4}{101.5}\\
CLIP & IN &\ci{17.91}{15.39}{20.85}&\ci{5.00}{4.32}{5.85}&\ci{80.9}{77.0}{84.8}&\ci{91.0}{88.9}{92.9}\\
& CM &\ci{17.07}{14.81}{19.63}&\ci{4.73}{4.12}{5.46}&\ci{85.7}{81.9}{89.7}&\ci{93.3}{91.5}{95.2}\\
\bottomrule
\end{tabular*}
\end{tabblock}

I computed $g_t^\top d_t^\circ/\norm{d_t^\circ}$ separately for each set, image and block. The ratio of the two means was \ci{1.182}{1.125}{1.239} in ViT and \ci{1.432}{1.323}{1.560} in CLIP. Weighting both sets by the damaged-state source length instead gave \ci{1.106}{1.046}{1.169} and \ci{1.491}{1.361}{1.644}. Weighting both by the control length gave \ci{1.040}{0.995}{1.083} and \ci{1.358}{1.259}{1.478}. These calculations use baseline directions. The finite and first-order control-weighted ViT estimates (1.04006 and 1.04019) coincide only after rounding.

\paragraph{Where the unit-length difference occurs.}
In block order from 8 to 12, mean source minus control projections per unit length were $0.0146$, $0.0138$, $0.0128$, $0.0054$ and $-0.0007$ in ViT. In CLIP they were $0.0152$, $0.0142$, $0.0030$, $0.0141$ and $0.2646$. For block 12 alone the paired differences were \ci{-0.0007}{-0.0080}{0.0062} and \ci{0.2646}{0.2106}{0.3205}. These projections include gradient magnitude. Appendix~\ref{app:cal} gives the separate calculation at the observed control lengths.

\subsection{Contributions to head calibration}\label{app:slope}
For development observation $i$ let $x_i$ be the unit head prediction and $R_i$ the observed recovery. The through-origin slope satisfies $\gamma-1=\sum_i x_i(R_i-x_i)/\sum_i x_i^2$. I split the discrepancy into the block 12 MLP correction for block 12 observations, the current and later corrections for blocks 8--11, and the error remaining after the full derivative. Each term is weighted by the head prediction. The signed average correction alone does not determine the slope.

\begin{tabblock}{slope}{\textbf{Additive contributions to the fitted head slope.} The first three rows sum to the last row minus one up to rounding. Post-hoc development analysis [95\% intervals], 200 images per model, both site sets and five blocks resampled together within class.}
\begin{tabular*}{\linewidth}{@{\extracolsep{\fill}}lcc@{}}
\toprule
Component & Supervised ViT & Zero-shot CLIP\\\midrule
Block 12 MLP & \ci{0.2486}{0.2082}{0.3070} & \ci{-0.0024}{-0.0355}{0.0286}\\
Blocks 8--11 updates & \ci{0.0064}{0.0044}{0.0097} & \ci{-0.0059}{-0.0085}{-0.0040}\\
Remaining prediction error & \ci{-0.0001}{-0.0122}{0.0101} & \ci{0.0052}{-0.0053}{0.0172}\\\midrule
Fitted slope & \ci{1.2549}{1.2139}{1.3121} & \ci{0.9969}{0.9623}{1.0290}\\
\bottomrule
\end{tabular*}
\end{tabblock}

\paragraph{Evaluation errors.}
With a shared norm slope, MAE was 0.10589 logits in ViT and 0.24638 in CLIP. Per-block slopes reduced it to 0.06986 and 0.18645 (42.96\% and 46.63\% of mean absolute recovery). Calibrated raw DLA yielded 0.03076 and 0.07488. Fitted head MAE exceeded unit-slope full MAE by \ci{0.02169}{0.01754}{0.02664} and \ci{0.05357}{0.04510}{0.06270}. Table~\ref{tab:slope} describes the development fit, not a decomposition of these evaluation errors.

\clearpage
\section{Feedback and subset interventions}\label{app:routes}
\subsection{Comparing the two restoration trajectories}
In each feedback condition I kept the source vectors and rival fixed. Let $f_{\rm live,0}$ and $f_{\rm live,180}$ denote margins before and after restoring all unedited positions with ordinary feedback. Define $f_{\rm clean,0}$ and $f_{\rm clean,180}$ analogously when patches see the clean class-token keys and values. The clean designation refers only to the cached feedback. The source deletion is present in all four runs. The contrast is
\[
 (f_{\rm live,180}-f_{\rm live,0})-(f_{\rm clean,180}-f_{\rm clean,0}).
\]
For a separate check, I recorded the five increments in Eq.~\eqref{eq:write} from each of the two unrestored trajectories. I replayed each sequence of fixed increments on the same ordinary damaged receiver, bypassing live recomputation of the increments. This holds the initial receiving computation constant while varying the supplied sequence.

\begin{tabblock}{feedback}{\textbf{Dependence on the altered class token.} Post-hoc, 200 paired ImageNet images per model. Differences are in logits. Rows estimate the same contrast under different restoration rules. The first row uses Bonferroni 97.5\% intervals for two models. The second gives pointwise 95\% intervals.}
\footnotesize
\begin{tabular*}{\linewidth}{@{\extracolsep{\fill}}lcc@{}}
\toprule
Contrast & Supervised ViT & Zero-shot CLIP\\\midrule
Live restorations & \ci{0.00001051}{0.00000182}{0.00001889} & \ci{0.002685}{0.000888}{0.004587}\\
Fixed increments & \ci{0.00001004}{0.00000254}{0.00001724} & \ci{0.002565}{0.001043}{0.004174}\\
\bottomrule
\end{tabular*}
\end{tabblock}

Across runs, maximum deviations from archived margins were $2.86\times10^{-6}$ and $1.53\times10^{-5}$ logits, both below $2\times10^{-5}$. Replacing feedback shifted the unrestored margin ($f_{\rm clean,0}-f_{\rm live,0}$) by \ci{0.00001235}{0.00000280}{0.00002155} and \ci{0.003515}{0.001503}{0.005573} logits (95\%). These intervals describe sampling variability. They do not bound numerical error.

A signed mean could hide opposing changes. I therefore divided the mean absolute within-image change in recovery by mean ordinary recovery. This ratio was \ci{0.0136}{0.0114}{0.0159}\% in ViT and \ci{2.69}{2.16}{3.31}\% in CLIP. Both remain small after removing cancellation across images.
The available tables do not report changes in \cls\ keys and values and the attention paid to them by patch queries. Baseline shifts check that substitution can affect the output but do not calibrate sensitivity to a known feedback signal.
\subsection{Subsets of the unedited positions}
The random estimate averages three nested subset sequences before class resampling (seed 20261215). With additive updates the expected random fraction is $k/180$. Across individual draws the 16-patch estimates ranged from 8.51\% to 8.70\% in ViT and 8.20\% to 9.11\% in CLIP.

\begin{tabblock}{curve}{\textbf{Recovery through unedited sites on ImageNet.} Post-hoc, 200 images per model. Entries give percentages of mean recovery from all 180 positions [pointwise 95\% intervals]. The last row gives the paired difference in logits at 16 positions.}
\footnotesize\setlength\tabcolsep{1pt}
\begin{tabular*}{\linewidth}{@{\extracolsep{\fill}}lrrrr@{}}
\toprule
&\multicolumn{2}{c}{Supervised ViT}&\multicolumn{2}{c}{Zero-shot CLIP}\\
Positions & Energy & Random & Energy & Random\\\midrule
1 & \ci{4.98}{4.36}{5.67} & \ci{0.62}{0.49}{0.77} & \ci{7.74}{6.29}{9.30} & \ci{0.51}{0.39}{0.63}\\
4 & \ci{16.96}{15.36}{18.70} & \ci{2.16}{1.96}{2.36} & \ci{23.26}{20.59}{26.13} & \ci{1.93}{1.66}{2.23}\\
16 & \ci{46.09}{42.73}{49.52} & \ci{8.61}{8.23}{9.00} & \ci{52.81}{49.11}{56.52} & \ci{8.52}{7.95}{9.13}\\
64 & \ci{86.94}{84.64}{89.09} & \ci{35.45}{34.69}{36.17} & \ci{87.23}{84.77}{89.57} & \ci{35.03}{34.15}{35.91}\\
180 & 100 & 100 & 100 & 100\\\midrule
Ranked minus random & \multicolumn{2}{c}{\ci{0.087122}{0.072862}{0.102975}} & \multicolumn{2}{c}{\ci{0.111058}{0.094502}{0.128910}}\\
\bottomrule
\end{tabular*}
\end{tabblock}

Extending the ranked set from 64 to 180 positions increased mean recovery by \ci{0.03036}{0.02466}{0.03642} logits in ViT and \ci{0.03203}{0.02571}{0.03860} in CLIP (Table~\ref{tab:curve}). Recovery fell on 2/200 and 41/200 images, respectively. Each decrease exceeded the replay tolerance of $2\times10^{-5}$ logits. This increment measures the effect of adding positions to the first 64. Restoring the last 116 alone could have a different effect.

The archived rankings reproduce all 400 energy orders and 1,200 random orders. Appendix~\ref{app:geometry} compares them with attention rankings and a spatial null.

\clearpage
\section{Selection and directional checks}\small\label{app:alignment}
\subsection{Selection specificity at fixed positions}\label{app:alt}
I retained the original layer, position and rival and sampled alternative active units meeting the factor-of-two criteria in Appendix~\ref{app:nomination}. I matched the length of each subtraction at its location. Each alternative deletion had its own damaged attention reference. I averaged three complete matches per image before comparing recovery through the unedited set. The positions remained gradient-selected.

\begin{tabblock}{alternatives}{\textbf{Unedited-set recovery after changing units.} Only complete matches enter these post-hoc comparisons in logits. Brackets give 95\% paired class-bootstrap intervals. Each subset covers 99 classes.}
\begin{tabular*}{\linewidth}{@{\extracolsep{\fill}}lrrrr@{}}
\toprule
Model & Matched images & Original & Alternative & Paired difference\\\midrule
ViT & 190/200 & 0.22925 & $-0.00676$ & \ci{0.23601}{0.20378}{0.27211}\\
CLIP & 186/200 & 0.24846 & $-0.01430$ & \ci{0.26277}{0.22868}{0.29904}\\
\bottomrule
\end{tabular*}
\end{tabblock}

Nine ViT and fourteen CLIP images lacked eligible matches. One additional ViT image failed dose matching. In Table~\ref{tab:alternatives} the original unit gave higher recovery on 190/190 and 178/186 images. In these paired subsets, changing units shifted mean deletion loss from $0.45761$ to $-0.01158$ in ViT and from $0.88801$ to $-0.05868$ logits in CLIP. Equal vector lengths did not cause equal damage. Dividing by these losses would obscure this distinction. This checks selection specificity. It cannot isolate a routing effect.

\subsection{Restricted windows and directional predictions}\label{app:restricted}

The block-12 MLP correction for control updates had signed and absolute means of 0.01065 and 0.01067 logits in ViT, 0.00053 and 0.01353 in CLIP. The paired source minus control difference in positive frequency was 0.5 percentage points in both models, with 95\% intervals $[-2.5,3.5]$ and $[-6.5,7.5]$. Both sets use the same selected edits. Similar frequencies do not establish equivalent responses.

The later-block term was positive throughout blocks 8--11 in ViT. In CLIP it changed from \ci{0.00176}{0.00016}{0.00345} at block 9 to \ci{-0.00694}{-0.00956}{-0.00412} at block 11.

For CLIP's matched difference, rank correlations were 0.862 for the head and 0.99959 for the full derivative. In ViT the full predictor reached MAE 0.00007 and $\rho=0.99993$. With its development slope it predicted CLIP's ClickMe mean of 0.02112 as 0.02113 (MAE 0.00041). All use observed control lengths (Appendix~\ref{app:cal}).

\begin{tabblock}{angle}{\textbf{Absolute cosine before output projection.} Means [95\% class-bootstrap intervals] across five blocks and 200 evaluation images. The other-class pool spans 99 classes. Post-hoc analysis.}
\footnotesize\setlength\tabcolsep{1pt}
\begin{tabular*}{\linewidth}{@{\extracolsep{\fill}}llccc@{}}
\toprule
Model & Patches & Same image & Same class, other image & Other class\\\midrule
ViT & Source & \ci{0.11296}{0.10784}{0.11810} & \ci{0.07306}{0.06653}{0.07984} & \ci{0.03085}{0.03052}{0.03119}\\
 & Control & \ci{0.10405}{0.09950}{0.10877} & \ci{0.06719}{0.06132}{0.07324} & \ci{0.03021}{0.02994}{0.03049}\\
CLIP & Source & \ci{0.06644}{0.06324}{0.06964} & \ci{0.04393}{0.04119}{0.04682} & \ci{0.03105}{0.03058}{0.03154}\\
 & Control & \ci{0.05402}{0.05099}{0.05707} & \ci{0.03993}{0.03752}{0.04241} & \ci{0.03094}{0.03057}{0.03134}\\
\bottomrule
\end{tabular*}
\end{tabblock}

Holding updates fixed, I swapped gradients (Table~\ref{tab:angle}). Same-image absolute cosines exceeded cross-class values by factors of 3.66 and 2.14 for sources and 3.44 and 1.75 for controls. For each gradient assignment define $\Delta$ as source minus control mean absolute cosine. The contrast $\Delta_{\rm same\ image}-\Delta_{\rm same\ class,\ other\ image}$ was \ci{0.00304}{-0.00049}{0.00651} and \ci{0.00842}{0.00503}{0.01181}. Same-class swaps retain the target but may change the rival. Signed control means were 0.0930 and 0.0341. Selection for alignment limits interpretation.

\begin{tabblock}{errors}{\textbf{Normalized errors for source restoration.} MAE as a percentage of mean absolute recovery in the specified window [95\% class intervals]. Both derivatives use unit slopes. The attention lock always spans blocks 8--12. Post-hoc evaluation, 200 images per model.}
\begin{tabular*}{\linewidth}{@{\extracolsep{\fill}}llcc@{}}
\toprule
Model & Restored blocks & Head derivative & Full derivative\\\midrule
ViT & 8--12 & \ci{27.04}{24.49}{29.64} & \ci{1.12}{0.86}{1.40}\\
 & 8--11 & \ci{53.69}{48.73}{58.21} & \ci{1.25}{0.93}{1.61}\\
CLIP & 8--12 & \ci{15.39}{13.09}{18.06} & \ci{1.98}{1.53}{2.47}\\
 & 8--11 & \ci{73.26}{63.30}{85.71} & \ci{2.77}{2.23}{3.41}\\
\bottomrule
\end{tabular*}
\end{tabblock}

The normalization in Table~\ref{tab:errors} is shared within each row.

\clearpage
\section{Spatial geometry of unedited patches}\label{app:geometry}
\subsection{What attention alone selects}
Energy combines how strongly the class token attends to a position with how much its value changes. To see how much the two rankings agree, I ranked unedited positions by the sum of damaged head-mean \cls\ attention over blocks 8--12. Across the 180 positions, mean within-image Spearman correlation with energy was \ci{0.594}{0.571}{0.616} in ViT and \ci{0.746}{0.726}{0.764} in CLIP.

Only 25.3\% and 37.6\% of the top 16 positions coincided (Table~\ref{tab:geometry}). Energy ranking maximizes covered energy by definition. The attention-ranked sets have no measured recovery. The comparison therefore describes a difference in the selected locations.

\begin{tabblock}{geometry}{\textbf{Overlap, energy coverage and proximity.} Overlap divides intersection size by $k$. Share gives the percentage of unedited energy covered by the indicated ranking. Distances use the energy-ranked set and are in patch widths. Post-hoc image means [95\% class-bootstrap intervals], 200 images per model.}
\begin{tabular*}{\linewidth}{@{\extracolsep{\fill}}llcc@{}}
\toprule
$k$ & Measure & Supervised ViT & Zero-shot CLIP\\\midrule
16 & Overlap (\%) & \ci{25.28}{23.06}{27.53} & \ci{37.56}{35.03}{40.12}\\
 & Energy rank, share (\%) & \ci{65.78}{63.72}{67.91} & \ci{66.77}{64.35}{69.17}\\
 & Attention rank, share (\%) & \ci{27.82}{25.05}{30.68} & \ci{39.03}{35.97}{42.15}\\
 & Nearest source & \ci{1.620}{1.558}{1.684} & \ci{1.691}{1.613}{1.773}\\
 & Difference from matched & \ci{-0.534}{-0.602}{-0.468} & \ci{-0.575}{-0.653}{-0.500}\\
\midrule
64 & Overlap (\%) & \ci{66.43}{65.12}{67.69} & \ci{72.82}{71.45}{74.13}\\
 & Energy rank, share (\%) & \ci{94.10}{93.27}{94.93} & \ci{91.38}{90.33}{92.40}\\
 & Attention rank, share (\%) & \ci{84.01}{82.40}{85.62} & \ci{83.46}{81.71}{85.15}\\
 & Nearest source & \ci{2.112}{2.048}{2.179} & \ci{2.183}{2.115}{2.255}\\
 & Difference from matched & \ci{-0.336}{-0.381}{-0.292} & \ci{-0.278}{-0.320}{-0.237}\\
\bottomrule
\end{tabular*}
\end{tabblock}

\subsection{Proximity after accounting for center bias}
I measured Euclidean distance to the nearest source on the $14\times14$ grid. For each selected position I averaged the same statistic over all unedited positions at its exact radius from the image center, including the position itself. Averaging these expectations preserves the selected radial histogram within each image. Negative differences indicate closer proximity than expected at those radii.

\renewcommand{\plotwidth}{.94}\fig{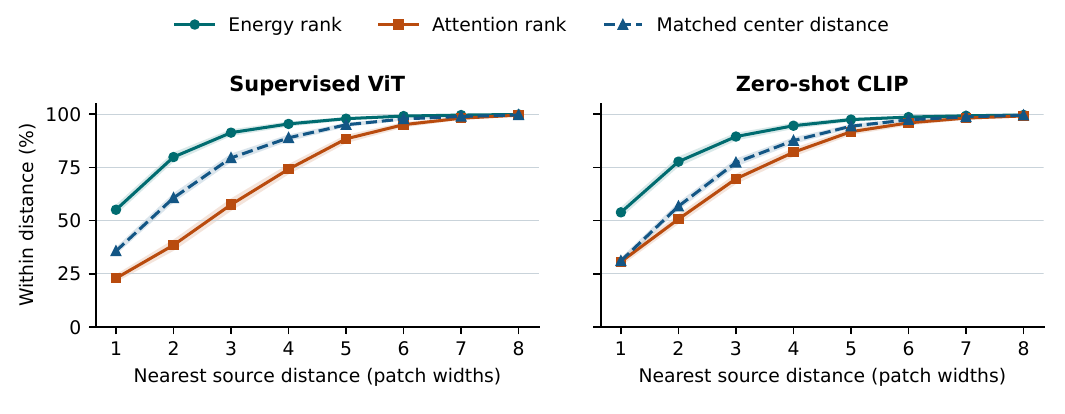}{Distance to the nearest edited patch.}{Each curve gives the mean fraction of 16 positions within the indicated distance, with pointwise 95\% class-bootstrap intervals. The matched curve uses the radii of the energy-ranked set. Post-hoc ImageNet analysis.}

In ViT and CLIP, 55.1\% and 53.9\% of the top 16 energy-ranked positions shared an edge with a source, compared with matched expectations of 35.7\% and 31.1\% (Figure~\ref{fig:distance}). Common foreground structure could contribute. These are distances between endpoints. They specify neither the path taken by a signal nor the share of recovery attributable to neighboring positions.
\end{document}